\documentclass[letterpaper]{article} %
\usepackage{aaai2027}  %
\usepackage[hyphens]{url}  %
\usepackage{graphicx} %
\usepackage{natbib}  %
\usepackage{caption} %
\usepackage{amsmath,amssymb,amsfonts}
\usepackage{algorithm}
\usepackage{algorithmic}
\usepackage{array}
\usepackage{booktabs}
\usepackage{multirow}
\title{Cross-Phase-Stable Prefix Anchoring with Compensatory Suffix Diffusion for Time-Conditioned DCE-MRI Synthesis}
\author{
    Jiacheng Zhong\textsuperscript{1,2}, Yifan Xue\textsuperscript{1,2},
    Congyu Zhang\textsuperscript{1,2}, Yahui Liu\textsuperscript{1,2},\\
    Jiasong Wu\textsuperscript{1,2}\corresponding,
    Huazhong Shu\textsuperscript{1,2}, Lotfi Senhadji\textsuperscript{3}
}
\affiliations{
    \textsuperscript{1}LIST, Key Laboratory of New Generation Artificial Intelligence Technology and Its Interdisciplinary Applications\\
    (Southeast University), Ministry of Education, Nanjing, 210096, China\\
    \textsuperscript{2}Jiangsu Provincial Joint International Research Laboratory of Medical Information Processing,\\
    Southeast University, Nanjing, 210096, China\\
    \textsuperscript{3}Centre de Recherche en Information Biom\'{e}dicale Sino-fran\c{c}ais (CRIBs),\\
    Univ-Rennes, INSERM, Rennes, F-35000, France\\
    jiachengzhong@seu.edu.cn, 230238541@seu.edu.cn, congyuzhang@seu.edu.cn,\\
    230229358@seu.edu.cn, jswu@seu.edu.cn, shu.list@seu.edu.cn,\\
    lotfi.senhadji@univ-rennes.fr
}

\begin{document}

\maketitle

\begin{abstract}
Multi-phase dynamic contrast-enhanced magnetic resonance imaging (DCE-MRI) repeatedly observes the same patient before and after contrast-agent administration, resulting in comparatively stable patient-specific information alongside time-varying enhancement. Existing full-target, dense-residual, and learned-factorization approaches account for this asymmetry in different ways, but do not empirically determine which source-derived components can be inherited unchanged and which must be generated for a queried post-contrast phase. We investigate this representation-allocation problem within the residual multi-scale hierarchy of a vector-quantized variational autoencoder (VQ-VAE). Cross-cohort analysis reveals a reproducible coarse-to-fine stability
gradient, with early-scale representations providing comparatively
stable candidates for a reusable pre-contrast anchor. A controlled oracle analysis further shows that, after fixing this prefix, re-quantizing the remaining target residual constructs an alternative, anchor-compatible suffix that recovers the post-contrast appearance with negligible reconstruction loss. Component-wise decoder sensitivity additionally indicates that the compensatory suffix responds more locally around contrast-enhancing regions. Based on these findings, we propose a prefix-anchored, time-conditioned diffusion framework that directly inherits and fixes the pre-contrast prefix, predicts only the compensatory suffix from the pre-contrast image and elapsed acquisition time, and reconstructs the target by adding the two components and decoding them with the frozen VQ-VAE. Experiments on multi-phase DCE-MRI synthesis demonstrate the effectiveness of the proposed representation-allocation strategy against representative baselines spanning full-target diffusion, image translation, and temporal-dynamics modeling.

\end{abstract}

\section{Introduction}
\label{sec:introduction}

\begin{figure}[th]
    \centering
    \includegraphics[width=0.8\linewidth]{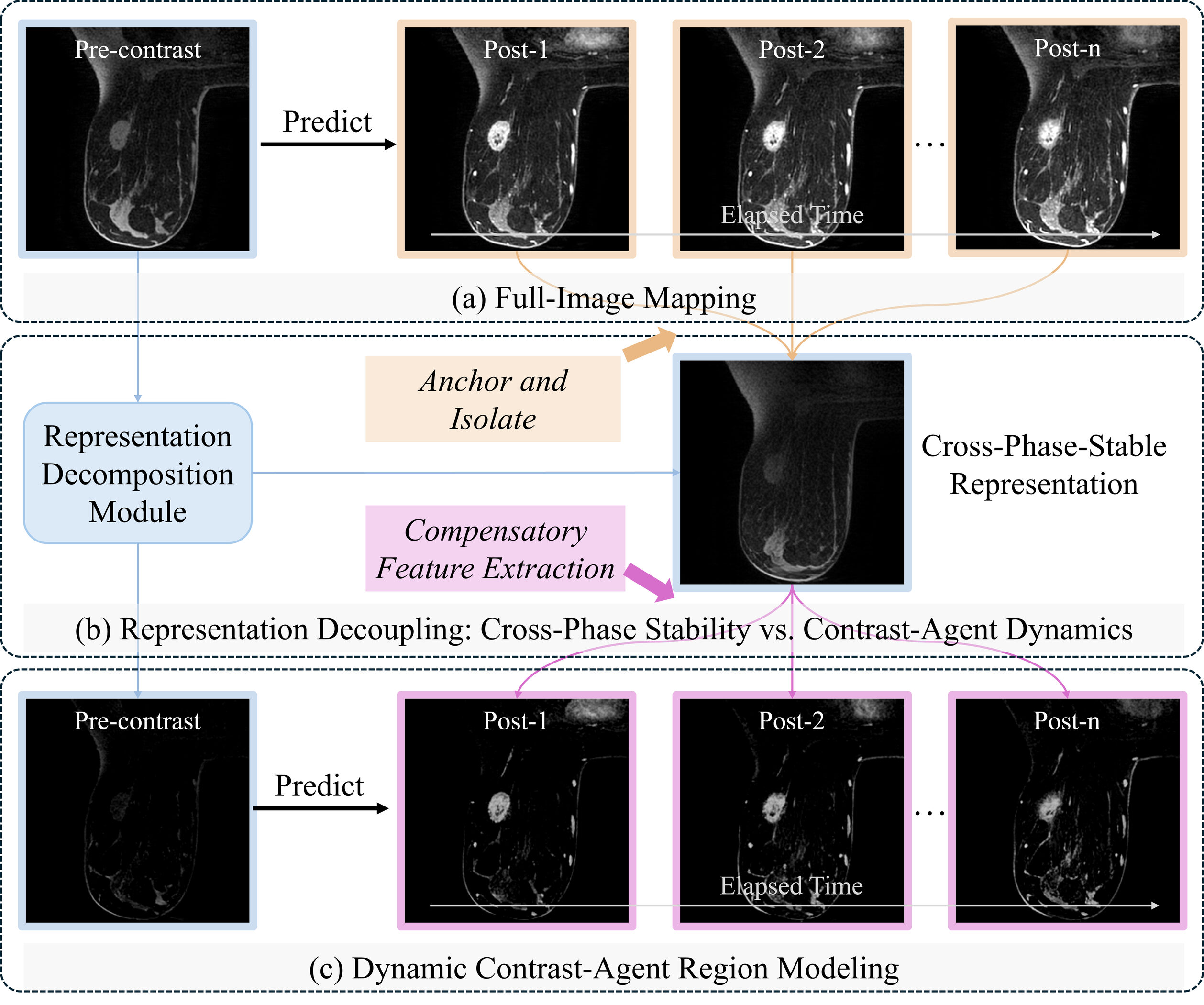}
    \caption{
    Motivation and workflow of the proposed representation-allocation framework.
    (a) Full-target methods jointly synthesize phase-stable patient information and time-varying enhancement.
    (b) Within the residual multi-scale hierarchy of a VQ-VAE, a comparatively phase-stable pre-contrast prefix is fixed as the anchor, while the remaining target residual is re-quantized into a compensatory suffix.
    (c) A time-conditioned model predicts the suffix from the pre-contrast image and elapsed time, after which it is added to the anchor and decoded by the frozen VQ-VAE to synthesize the queried phase.
}
    \label{fig:motivation}
\end{figure}

In oncologic imaging, dynamic contrast-enhanced magnetic resonance imaging (DCE-MRI) uses serial T1-weighted acquisitions following gadolinium administration to characterize tumor morphology, perfusion, vascular permeability, and enhancement kinetics, supporting diagnosis, staging, treatment assessment, and surveillance \cite{2_2007_BJC,59_2026_LRHA}. However, its cost, patient burden, and safety concerns \cite{3_2021_Radiology} motivate deep learning models that synthesize post-contrast images from non-contrast acquisitions, potentially reducing reliance on contrast-enhanced examinations \cite{5_2021_TLDH,60_2026_EurRadiol}.

Unlike conventional image-to-image translation between distinct imaging
domains, multi-phase DCE-MRI comprises repeated observations of the same
patient before and after the controlled intervention of contrast-agent
administration. When acquisition and preprocessing preserve spatial correspondence, the patient-specific anatomical layout---including organ
boundaries and coarse tissue organization---remains comparatively stable
across phases, whereas signal intensity, local texture, vascular
conspicuity, and lesion enhancement evolve with contrast-agent uptake,
perfusion, and washout \cite{36_2024_CNA}. This asymmetry motivates a
functional distinction between information that may be reused from the
pre-contrast observation and information that must be inferred for a
specific post-contrast phase. Prior studies partly separate anatomy from contrast-related appearance through content--style decomposition, specialized feature branches, or invariant and variant representations
\cite{40_2024_CMIG,47_2024_MICCAI,52_2025_MICCAI}.
Can cross-phase evidence identify target components stable enough to inherit unchanged from the pre-contrast observation, while the remaining components compensate for phase-specific changes without sacrificing reconstruction fidelity?

Existing virtual enhancement methods address this asymmetry in three ways. Full-target convolutional, adversarial, and diffusion models synthesize each post-contrast image from one or more non-contrast acquisitions, regenerating both stable anatomy and time-varying enhancement \cite{15_2023_Radiology,7_2024_CMIG,19_2022_NeurIPS,24_2024_TMI,28_2026_tip}. Dense-residual methods predict contrast-induced subtraction or residual images across the full spatial field without isolating reusable source components \cite{42_2025_MICCAI_workshop,43_2026_PMLR}. Decomposition methods learn shared and phase-specific factors through architectural separation, latent alignment, or task-specific regularization \cite{46_2022_SSMI,47_2024_MICCAI,52_2025_MICCAI}. This factorization depends on the model and need not preserve the shared component unchanged from the observed source.

Longitudinal and world models characterize changes over time or after an intervention. They use neural ODE/SDE dynamics to predict future states over varying horizons \cite{33_2025_ICASSP,37_2024_TMI}, simulate action-conditioned outcomes \cite{34_2025_ICCV}, or synthesize DCE-MRI at queried elapsed times with trajectory-consistency regularization \cite{35_2026_CVPR}. Treating a post-contrast observation as the evolution of the pre-contrast state implicitly distinguishes persistent anatomy from contrast-induced changes. This distinction enters through conditioning and learned dynamics. The model still evolves a complete segmentation, image, or latent representation, leaving open which source components can be inherited unchanged and which must be generated for the queried phase.

We fix reusable source information and generate only the target-dependent compensation (Fig.~\ref{fig:motivation}). Using a VQ-VAE \cite{48_2017_NeurIPS} with residual multi-scale quantization \cite{38_2024_NeurIPS}, we inherit a cross-phase-stable pre-contrast prefix. Three analyses support this choice. First, independently tokenized pre- and post-contrast images
exhibit a coarse-to-fine similarity gradient, identifying early residual
scales as reuse candidates without assuming exact native invariance.
Second, fixing the pre-contrast K1--K4 contribution makes the prefix
identical across queried phases by construction, while target-residual
re-quantization produces an anchor-compatible suffix with negligible loss
of reconstruction fidelity. Third, prefix-only decoding and cross-subject
anchor swapping indicate that the anchor controls coarse subject-specific
layout, whereas decoder sensitivity associates the compensatory suffix
with localized responses around enhancing regions. Thus, the original
post-contrast token sequence need not be reproduced. At inference, a
time-conditioned diffusion model predicts the suffix from the pre-contrast
image and elapsed acquisition time, adds it to the fixed anchor, and
decodes the result with the frozen VQ-VAE.

Our main contributions are:
\begin{itemize}
    \item We formulate multi-phase DCE-MRI synthesis as a
    representation-allocation problem, extending generic learned
    decomposition to the stronger requirement of identifying and fixing a
    reusable source-derived representation.

    \item We characterize the cross-phase stability and compensatory
    capacity of a residual multi-scale VQ hierarchy. Controlled anchoring,
    residual re-quantization, and decoder diagnostics establish a
    reusable prefix and an alternative target suffix that preserves
    reconstruction fidelity while exhibiting distinct spatial effects.

    \item We develop a prefix-anchored, time-conditioned diffusion
    framework that predicts only the anchor-compatible compensatory suffix
    from the pre-contrast image and acquisition time, then combines it
    with the fixed prefix to synthesize the target phase.
\end{itemize}

\section{Related Work}
\label{sec:related-work}

\subsection{Virtual Contrast-Enhanced Synthesis and Residual Prediction}
Virtual contrast-enhanced synthesis commonly maps one or more
non-contrast acquisitions to a contrast-enhanced target. Representative
convolutional and adversarial methods incorporate task-specific supervision
or contrast-aware features. T1c-ET jointly synthesizes contrast-enhanced
brain MRI and segments enhancing tumors \cite{6_2024_AJNR}, while CKAP-Net
transfers enhancement knowledge and preserves multi-scale anatomical cues
for NCCT-to-CECT translation \cite{30_2025_MIA}. Diffusion approaches
further model the conditional target distribution with content- or
structure-preserving constraints \cite{8_2025_PR,22_2024_EMBC}.
Other diffusion targets include prostate masks \cite{zhong2025prosegdiff} and immunohistochemical features inferred from routine histology \cite{zhong2026diffusion}. For
multiphase synthesis, DCE-diff generates early- and late-response prostate
DCE-MRI \cite{32_2024_CVPR}, whereas CFPS-Diff uses order-aware
contrast-flow conditioning and phase-specific supervision for multiphase
CECT \cite{25_2025_MICCAI}. Recent work predicts contrast-induced residuals. Subtraction-image targets outperform direct post-contrast targets \cite{42_2025_MICCAI_workshop}, and ResDCE-diff
denoises residuals between multimodal non-contrast inputs and DCE-MRI
targets \cite{43_2026_PMLR}. These approaches account for contrast-specific information, but full-target methods regenerate anatomy along with enhancement and dense-residual methods still predict changes across the full image. Both leave open which scales of the source representation can be inherited unchanged.

\subsection{Temporal Medical Image Prediction and World Models}
Beyond phase-wise translation, recent studies model medical changes as
time- or action-conditioned state transitions. Lachinov \emph{et al.}
evolve baseline embeddings with a Neural ODE to predict segmentations at
arbitrary future times \cite{37_2024_TMI}, while ImageFlowNet learns
multi-resolution ODE/SDE vector fields for continuous-time image
forecasting from irregularly sampled observations
\cite{33_2025_ICASSP}. More closely related to DCE-MRI, CC-Net conditions
latent diffusion on the pre-contrast image, continuous acquisition time,
and textual metadata through ControlNet \cite{44_2024_MICCAI}. Medical
world models further introduce explicit transition semantics. MeWM combines
a vision-language treatment policy with action-conditioned 3D latent
diffusion and survival evaluation \cite{34_2025_ICCV}.
Histology and genomic profiles also inform survival prediction \cite{zhong2026adasurvmamba}. MRI CEKWorld
predicts enhanced MRI at arbitrary elapsed times, constructing
patient-specific templates from phase-latent covariance and regularizing
densified temporal trajectories through virtual time points
\cite{35_2026_CVPR}. These temporal models evolve a complete segmentation, image, or latent state. In particular, MRI CEKWorld softly constrains the spatial statistics and trajectory of fully synthesized latents. Our approach complements trajectory modeling by fixing an empirically stable pre-contrast prefix and generating only the compensatory suffix for each phase.

\subsection{Structure--Enhancement Representation Decomposition}

Separating stable anatomy from acquisition-dependent appearance offers
another route to preserving patient-specific structure. SDNet factorizes
medical images into spatial anatomy and non-spatial modality
representations \cite{45_2019_MIA}. In DCE-MRI, Cai \emph{et al.} separate
domain-invariant content from contrast-specific attributes for deformable
registration \cite{39_2023_CMIG}, while Sun \emph{et al.} separate
anatomical content and contrast style for image synthesis and
time--intensity-constrained registration \cite{40_2024_CMIG}. For virtual
enhancement, BICEPS uses a dual-path decoder to jointly synthesize
post-contrast MRI and a contrast-enhancement map
\cite{46_2022_SSMI}; FDA-VAE promotes shared and phase-specific factors
through latent alignment and bidirectional training
\cite{52_2025_MICCAI}; and CAVM reuses dose-invariant tokens while updating
dose-variant tokens across virtual contrast doses
\cite{47_2024_MICCAI}. BICEPS learns its decomposition through separate decoding paths and image-level objectives. Its evaluation covers a single pre/post pair at a fixed dose, and it does not preserve the pre-contrast structural representation as a fixed anchor. CAVM explicitly reuses dose-invariant tokens, but its continuous feature branches predefine the split and its intermediate doses are synthetic. Stability across acquired phases and the boundary between stable and enhancement-sensitive discrete scales thus remain empirical questions. We measure stability across independently tokenized phases, then test whether a fixed pre-contrast prefix and a re-quantized target residual can reconstruct the target phase.

\subsection{Multi-Scale Discrete Representations with VQ-VAE}

Hierarchical discrete representations provide a natural mechanism for making such reuse explicit and operational. VQ-VAE maps encoder features to discrete codebook entries
\cite{48_2017_NeurIPS}; VQ-VAE-2 organizes them into multiple resolution
levels \cite{49_2019_NeurIPS}; and HQ-VAE represents coarse structure with
higher-level codes while lower-level codes compensate for residual details
\cite{41_2022_NeurIPS}. VAR further reformulates image autoregression as
coarse-to-fine next-scale prediction using residual multi-scale VQ
tokenization \cite{38_2024_NeurIPS}. Medical extensions include AR-Seg,
which progressively predicts multi-scale segmentation tokens
\cite{50_2025_MICCAI}, and MedVAR, which trains a medical multi-scale VQ
tokenizer for image generation \cite{51_2026_arxiv}. These models predict the full token pyramid in scale order. We instead use scale to select the pre-contrast prefix to inherit and the enhancement-sensitive suffix to generate. In our comparison, conventional U-Net and VAE encoders also produce multi-scale features, but their cross-phase cosine similarity lacks the pronounced coarse-to-fine decline seen in residual VQ tokens (Section~\ref{subsubsec:phase-invariant-tokens}).

\begin{figure*}[th]
    \centering
    \includegraphics[width=0.95\textwidth]{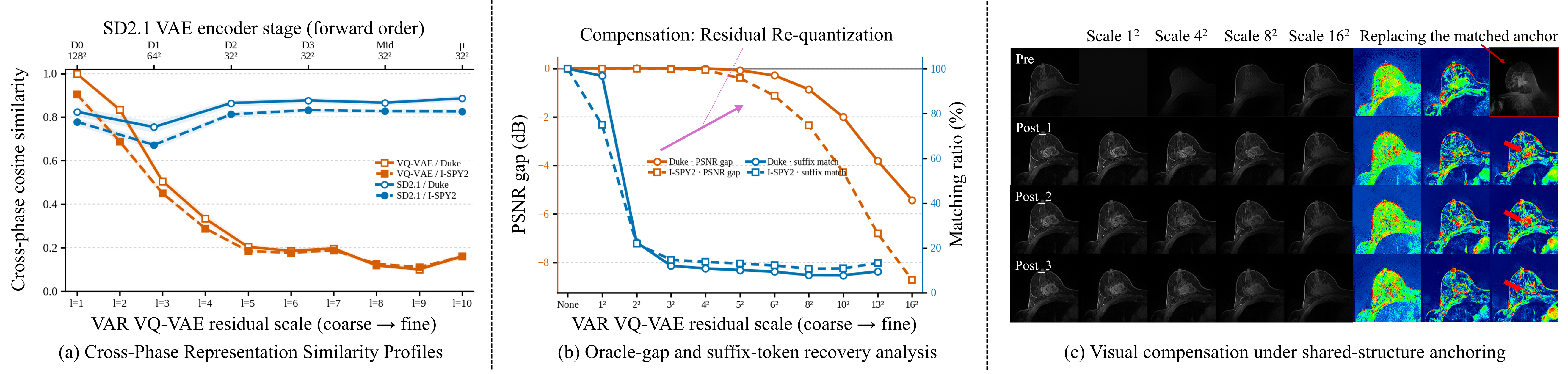}
    \caption{
        Analysis of the residual multi-scale VQ hierarchy.
        (a) Cross-phase similarity of residual VQ embeddings, with frozen SD2.1
        VAE features as a continuous reference; solid and dashed curves denote
        Duke and I-SPY2, respectively.
        (b) Suffix-token agreement and PSNR gap under increasing pre-contrast
        anchor lengths.
        (c) Representative Duke examples of prefix-only and anchor-conditioned        post-contrast reconstruction, together with independently normalized        decoder responses to \(5\%\) component perturbations. Replacing the        matched K1--K4 anchor with another subject's while retaining the suffix        causes global distortion, indicating subject-specific coarse-layout        control and cross-subject non-interchangeability. The compensatory        suffix responds more locally around enhancing regions.
}
    \label{fig:vqvae-analysis}
\end{figure*}
\section{Methodology}
\label{sec:methodology}

\subsection{Problem Definition}
\label{subsec:problem-definition}
Let \(x_i^{0}\) denote the pre-contrast image of the \(i\)-th subject, and let
\(x_i^{t}\) denote the corresponding post-contrast image acquired at elapsed
time \(t\) after contrast-agent administration. We formulate multi-phase
DCE-MRI synthesis as learning the patient-specific, time-conditioned
transition
\begin{equation}
    p_{\theta}\left(x_i^{t}\mid x_i^{0},t\right),
    \qquad
    \hat{x}_i^{t}\sim
    p_{\theta}\left(\,\cdot\mid x_i^{0},t\right),
    \label{eq:time-conditioned-transition}
\end{equation}
where contrast-agent administration defines the intervention and is fixed
by the acquisition protocol. Given a set of query times
\(\mathcal{T}_i=\{t_m\}_{m=1}^{M_i}\), the model generates the corresponding
post-contrast sequence
\(\{\hat{x}_i^{t_m}\}_{m=1}^{M_i}\).

\subsection{Representation Allocation in a Residual VQ Hierarchy}
\label{subsec:vqvae}
We derive a cross-phase representation allocation from the residual
multi-scale VQ hierarchy by measuring scale-wise stability and testing
whether target-residual re-quantization can compensate for a fixed
pre-contrast prefix. These analyses yield the anchor--suffix representation used by the subsequent generative model.

\subsubsection{Residual Multi-Scale VQ Tokenization}
\label{subsubsec:residual-vq-tokenization}

We adopt the frozen residual multi-scale VQ tokenizer of VAR \cite{38_2024_NeurIPS}. For an image \(x\), the encoder produces \(z_x=E_{\phi}(x)\in\mathbb{R}^{H'\times W'\times D}\).
Let \(\mathcal{C}=\{e_j\}_{j=1}^{N}\) denote the codebook and \(\Omega_l\) the token grid at scale \(l\), ordered from coarse to fine. For any residual \(r\), define
\begin{equation}
\begin{aligned}
k_l^p(r) &=\arg\min_{j\in\{1,\ldots,N\}} \left\|[P_l(r)]^p-e_j\right\|_2^2,\\
\mathcal{Q}_l(r)
&=U_l\!\left(\{e_{k_l^p(r)}\}_{p\in\Omega_l}\right),
\end{aligned}
\label{eq:multi-scale-quantization}
\end{equation}
where \(P_l\) projects \(r\) onto \(\Omega_l\), and \(U_l\) maps the
selected embeddings back to the common latent resolution. Starting from
\(r_x^{(0)}=z_x\), residual tokenization proceeds as
\begin{equation}
\begin{aligned}
\hat z_x^{(l)} &= \mathcal{Q}_l(r_x^{(l-1)}), \qquad
r_x^{(l)} = r_x^{(l-1)} - \hat z_x^{(l)}, \\
z_q(x) &= \sum_{l=1}^{L}\hat z_x^{(l)}, \qquad
\hat x^{\mathrm{VQ}} = D_{\psi}(z_q(x)).
\end{aligned}
\label{eq:residual-tokenization}
\end{equation}

This yields an ordered token hierarchy without assigning phase-specific
roles to individual scales a priori.

\subsubsection{Cross-Phase Stability of the Residual Token Hierarchy}
\label{subsubsec:phase-invariant-tokens}

For pre- and post-contrast images paired on the native acquisition grid \((x^0,x^t)\), we measure
the cross-phase stability of scale \(l\) by
\begin{equation}
C_l=
\mathbb{E}_{(x^0,x^t)}
\left[
\frac{1}{|\Omega_l|}
\sum_{p\in\Omega_l}
\operatorname{cos}
\left(e_{k_l^p(x^0)},e_{k_l^p(x^t)}\right)
\right].
\label{eq:cross-phase-token-similarity}
\end{equation}

Figure~\ref{fig:vqvae-analysis}(a) additionally reports same-position
similarity from frozen SD2.1 VAE stages \cite{53_2022_CVPR} as a
continuous reference. In both cohorts, residual VQ similarity decreases
markedly from coarse to fine, whereas the SD2.1 profile remains
non-monotonic. Although early-scale similarity is lower on I-SPY2, its
relative ordering is preserved. Thus, early residual scales provide
comparatively stable reuse candidates, but similarity alone neither
implies exact invariance nor determines the anchor boundary.

\subsubsection{Prefix Anchoring and Compensatory Re-Quantization}
\label{subsubsec:vqvae-compensation}

\begin{figure}[!t]
    \centering
    \includegraphics[width=\linewidth]{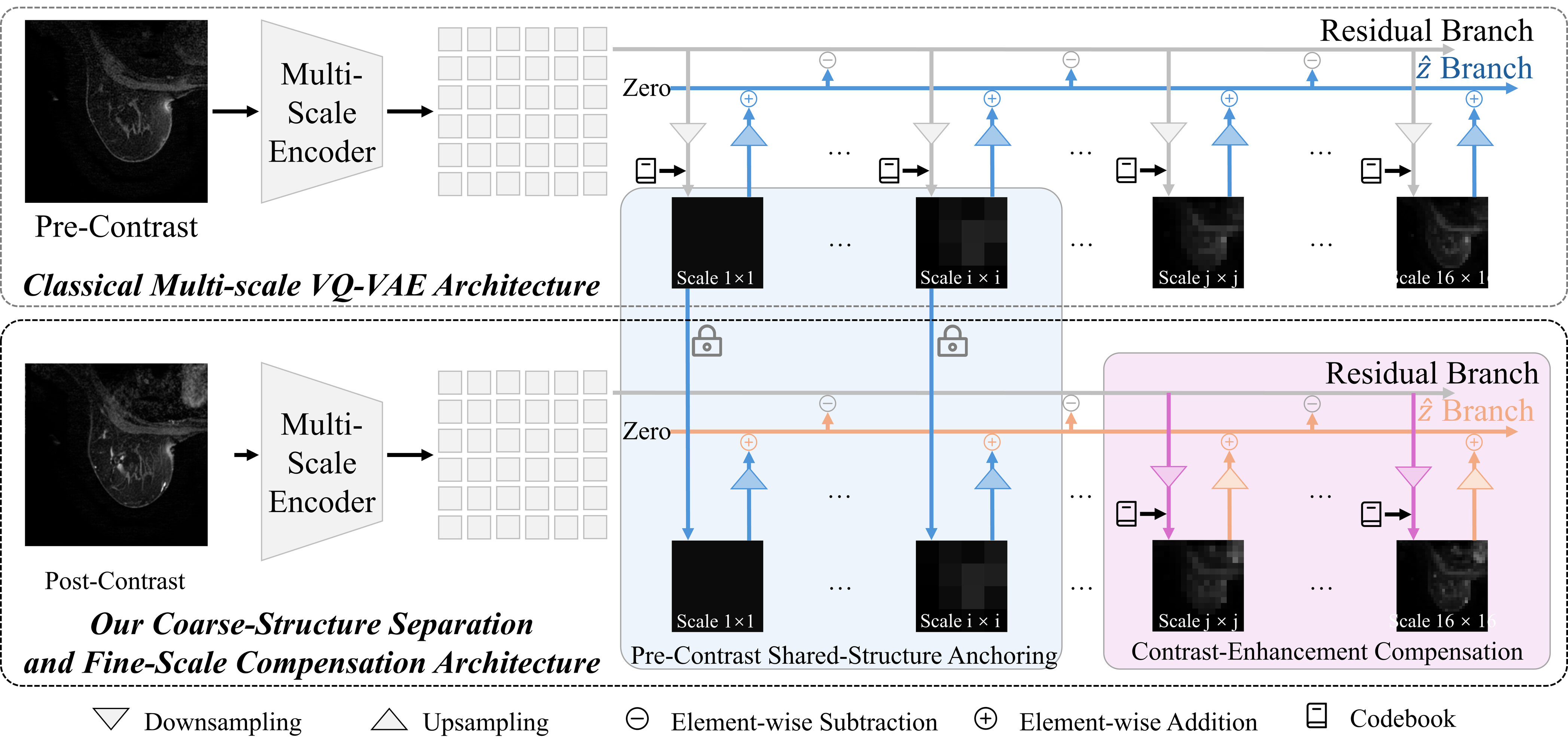}
    \caption{
    Illustration of Re-Quantization strategy.
    }
    \label{fig:vqvae-module}
\end{figure}
Cross-phase stability identifies candidate prefix scales, but does not
show whether they can replace the corresponding target prefix without
degrading reconstruction. Because residual quantization is path
dependent, replacing an early prefix changes the residual presented to
every later scale; the original target suffix therefore cannot
generally be copied onto a pre-contrast prefix. We instead perform the
target-access oracle illustrated in Fig.~\ref{fig:vqvae-module}.

Let \(z_t=E_{\phi}(x^t)\) and define the first \(K\) scale
contributions of an image as
\begin{equation}
A_K(x)=\sum_{l=1}^{K}\hat z_x^{(l)},\qquad
\tilde r_{t|0,K}^{(K)}=z_t-A_K(x^0).
\label{eq:pre-contrast-anchor}
\end{equation}
After imposing the pre-contrast anchor, the remaining target residual
is sequentially re-quantized using Eq.~(\ref{eq:multi-scale-quantization}):
\begin{equation}
\begin{aligned}
\tilde k_{t|0,K,l}^{p}
&= k_l^p\!\left(\tilde r_{t|0,K}^{(l-1)}\right),
\qquad
\tilde z_{t|0,K}^{(l)}
= \mathcal{Q}_l\!\left(\tilde r_{t|0,K}^{(l-1)}\right),\\
\tilde r_{t|0,K}^{(l)}
&= \tilde r_{t|0,K}^{(l-1)}
-\tilde z_{t|0,K}^{(l)},\qquad l>K .
\end{aligned}
\label{eq:anchored-requantization}
\end{equation}
The resulting compensatory suffix and reconstruction are
\begin{equation}
\widetilde S_{t|0,K}
=\sum_{l=K+1}^{L}\tilde z_{t|0,K}^{(l)},
\tilde x_{t|0,K}
=D_{\psi}\!\left(A_K(x^0)+\widetilde S_{t|0,K}\right).
\label{eq:anchored-reconstruction}
\end{equation}
Thus, the later codes are selected under the residual state induced by
the fixed source anchor.

As shown in Fig.~\ref{fig:vqvae-analysis}(b), suffix-token agreement
decreases from \(96.4\%\) at K1 to \(10.6\%\) at K4 on Duke, and from
\(74.9\%\) to \(13.8\%\) on I-SPY2. Nevertheless, the PSNR loss at K4
remains only \(0.012\) and \(0.070\) dB, respectively. Extending the
anchor to K5 increases the losses to \(0.084\) and \(0.398\) dB, with
further degradation thereafter. This recurring transition supports K4
as the working boundary.

For the resulting K1--K4/K5--K10 partition, define
\begin{equation}
\begin{aligned}
S_4(x^t)
&= \sum_{l=5}^{10}\hat z_t^{(l)},\\
\Delta_{\gamma}(A,S)
&= \left|D_{\psi}(A+\gamma S)-D_{\psi}(A+S)\right|,
\end{aligned}
\label{eq:component-decoder-response}
\end{equation}
where $\gamma=1.05$. As shown in Fig.~\ref{fig:vqvae-analysis}(c), the original and
compensatory suffixes elicit more localized decoder responses than the
complete target representation, with the compensatory response
concentrated around enhancing regions in the displayed cases.

\subsection{Prefix-Anchored Time-Conditioned Suffix Diffusion}
\label{subsec:structure-anchored-diffusion}

Because oracle construction of the anchor-compatible suffix requires the
target latent, we learn to predict its aggregated contribution from the
pre-contrast image and acquisition time while keeping the anchor and
VQ-VAE fixed.

\begin{figure}[t]
\centering
\includegraphics[width=0.8\linewidth]{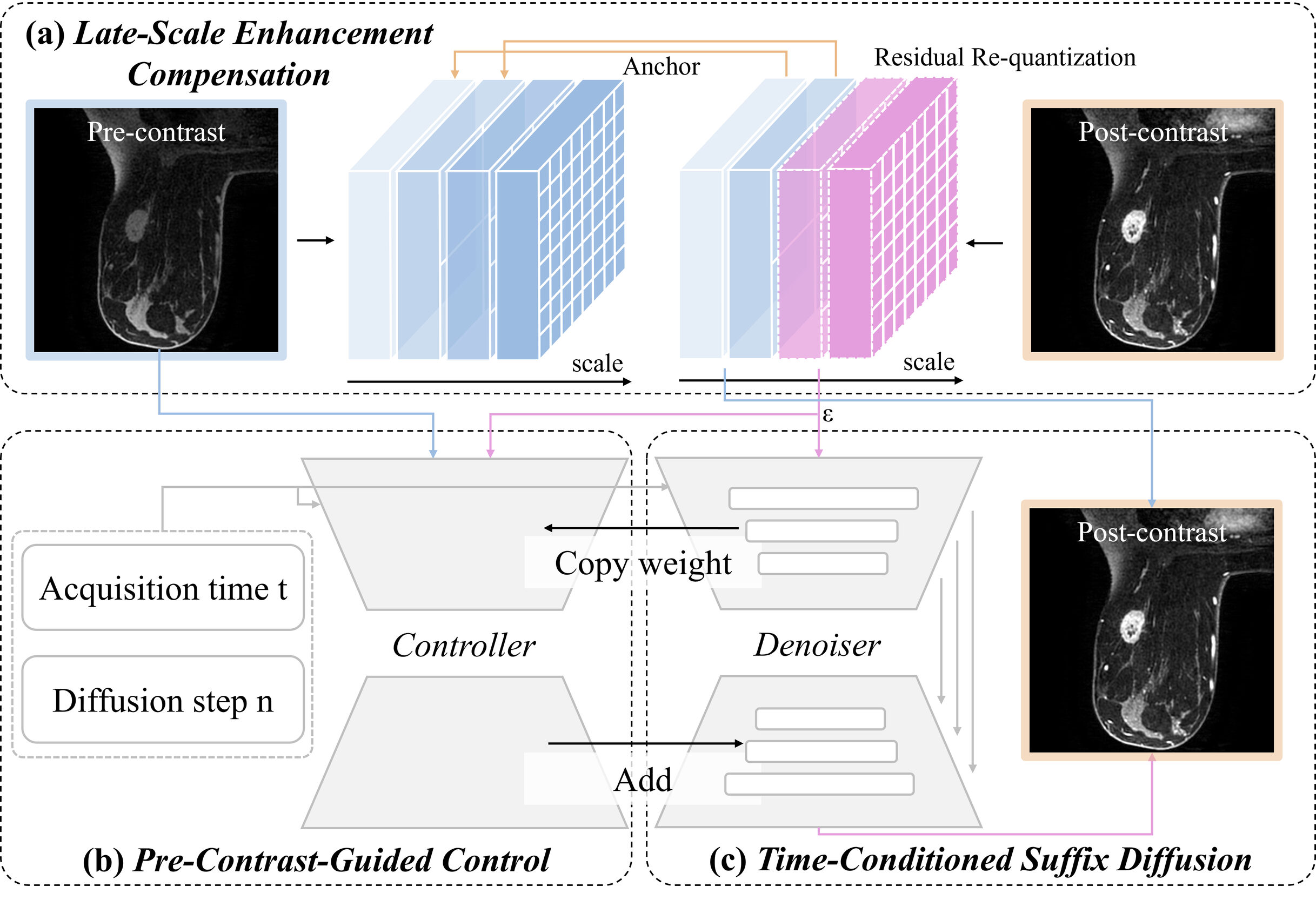}
\caption{
    Prefix-anchored suffix-diffusion framework. %
}
\label{fig:architecture}
\end{figure}

\subsubsection{Compensatory Suffix Target}
\label{subsubsec:suffix-concentration}

For each native-grid pair \((x_i^0,x_i^t)\), the diffusion target is the
aggregated K5--K10 contribution obtained by the prefix-constrained
re-quantization in Eq.~\eqref{eq:anchored-requantization}:
\begin{equation}
S_i^{t,\star}=\sum_{l=5}^{10}\tilde z_{i,t|0,4}^{(l)},
\qquad
Y_i^t = \left(S_i^{t,\star}-\mu\right)\oslash\sigma ,
\label{eq:suffix-diffusion-target}
\end{equation}
where \(\mu\) and \(\sigma\) are channel-wise statistics estimated from the augmented training targets. Although constructed through scale-wise re-quantization during training, \(S_i^{t,\star}\) is predicted as an aggregated continuous suffix; the target image is not required at inference.

\subsubsection{Source- and Time-Conditioned Suffix Diffusion}
\label{subsubsec:time-conditioned-suffix-diffusion}

We use \(n\) for the diffusion step and \(t\) for elapsed acquisition
time. Given perturbed noise
\(\tilde{\epsilon}=\epsilon+0.05\epsilon'\), where
\(\epsilon,\epsilon'\overset{\mathrm{i.i.d.}}{\sim}\mathcal{N}(0,I)\),
the noisy suffix and velocity target are
\begin{equation}
\begin{aligned}
Y_{i,n}^t
&=
\sqrt{\bar{\alpha}_n}Y_i^t
+
\sqrt{1-\bar{\alpha}_n}\tilde{\epsilon},\\
v_{i,n}^t
&=
\sqrt{\bar{\alpha}_n}\tilde{\epsilon}
-
\sqrt{1-\bar{\alpha}_n}Y_i^t,
\end{aligned}
\label{eq:suffix-forward-process}
\end{equation}
where \(\bar{\alpha}_n\) is determined by the noise schedule.

Training has two stages. We first train a time-conditioned Denoiser
\(\mathcal{F}_{\theta}\) without image control and select
\(\theta^\star\) on the validation set. After freezing
\(\theta^\star\), we initialize an encoder-side ControlNet
\(\omega\) from the shape-compatible Denoiser weights and train it to
inject multi-scale residuals through zero-initialized projections,
conditioned on the noisy suffix and full pre-contrast image. Both networks
use additive embeddings of \(n\) and \(t\), with objectives

\begin{equation}
\begin{aligned}
\mathcal{L}_{\mathrm{den}}(\theta)
&=
\mathbb{E}
\left[
\left\|
\mathcal{F}_{\theta}(Y_{i,n}^t,n,t)-v_{i,n}^t
\right\|_2^2
\right],\\
\mathcal{L}_{\mathrm{ctrl}}(\omega;\theta^\star)
&=
\mathbb{E}
\left[
\left\|
\mathcal{F}_{\theta^\star,\omega}
(Y_{i,n}^t,x_i^0,n,t)-v_{i,n}^t
\right\|_2^2
\right],
\end{aligned}
\label{eq:suffix-diffusion-loss}
\end{equation}
with only \(\omega\) optimized in the second stage.

At inference, controlled DDIM sampling produces a normalized suffix
\(\hat{Y}_i^t\), and the frozen VQ-VAE reconstructs
\begin{equation}
\hat{x}_i^t
=
D_{\psi}
\left(
A_4(x_i^0)
+
\left[\sigma\odot\hat{Y}_i^t+\mu\right]
\right).
\label{eq:structure-anchored-generation}
\end{equation}
The inherited K1--K4 prefix and predicted K5--K10 suffix are added before
frozen decoding, without access to the target image or latent at inference.

\section{Experiments}
\label{sec:experiments}
\begin{table*}[th]
    \centering

    \renewcommand{\arraystretch}{1.15}
    \setlength{\tabcolsep}{1.5pt}
    \small
    \begin{tabular}{lccccc|ccccc}
        \toprule
        \multirow{2}{*}{\textbf{Methods}}
        & \multicolumn{5}{c|}{\textbf{Duke-Breast-Cancer-MRI}}
        & \multicolumn{5}{c}{\textbf{I-SPY2}} \\
        \cmidrule(lr){2-6}
        \cmidrule(lr){7-11}
        & \textbf{MAE $\downarrow$}
        & \textbf{RMSE $\downarrow$}
        & \textbf{PSNR $\uparrow$}
        & \textbf{SSIM $\uparrow$}
        & \textbf{LPIPS $\downarrow$}
        & \textbf{MAE $\downarrow$}
        & \textbf{RMSE $\downarrow$}
        & \textbf{PSNR $\uparrow$}
        & \textbf{SSIM $\uparrow$}
        & \textbf{LPIPS $\downarrow$} \\
        \midrule

        ControlNet Baseline (ICCV'23)
        & 0.053 & 0.089 & 22.091 & 0.597 & 0.194
        & 0.074 & 0.096 & 21.031 & 0.507 & 0.473 \\

        MRI-CEKWorld (CVPR'26)
        & \underline{0.042} & 0.071 & 23.270 & 0.605 & \underline{0.176}
        & \underline{0.058} & 0.085 & 21.758 & 0.515 & \underline{0.370} \\

        ImageFlowNet (ICASSP'25)
        & \underline{0.042} & \underline{0.068} & \textbf{24.713} & \underline{0.614} & 0.188
        & 0.059 & \underline{0.084} & \underline{22.231} & 0.507 & 0.372 \\

        CycleDiff (TIP'26)
        & 0.052 & 0.091 & 22.479 & 0.582 & 0.239
        & 0.067 & 0.094 & 21.262 & 0.548 & 0.422 \\

        T2I (AAAI'24)
        & 0.045 & 0.086 & 23.482 & 0.603 & 0.193
        & 0.060 & 0.093 & 21.549 & \underline{0.561} & 0.411 \\

        \midrule
        \textbf{Ours}
        & \textbf{0.034} & \textbf{0.062} & \underline{24.480} & \textbf{0.664} & \textbf{0.170}
        & \textbf{0.052} & \textbf{0.081} & \textbf{22.269} & \textbf{0.632} & \textbf{0.234} \\

        \bottomrule
    \end{tabular}
    \caption{Quantitative comparison on the held-out
    Duke-Breast-Cancer-MRI test set and the zero-shot external
    BreastDCEDL-I-SPY2 test set. Best results are shown in \textbf{bold}, and
    second-best results are \underline{underlined}.}
    \label{tab:quantitative_comparison}
\end{table*}

\subsection{Datasets}
\label{subsec:datasets}

We train and select all models exclusively on Duke-Breast-Cancer-MRI, and evaluate the frozen models on both the held-out Duke test split and the predefined BreastDCEDL-I-SPY2 test split, with the latter serving as a zero-shot external evaluation of cross-dataset generalization.

\paragraph{Duke-Breast-Cancer-MRI.}
Duke-Breast-Cancer-MRI \cite{54_2018_BJC} contains one pre-contrast
and up to four post-contrast breast MRI phases from 922 patients. We use an 842/50/30-patient training/validation/test split and lesion-centered single-breast cropping,
yielding 72,249/4,852/3,447 paired slices.

\paragraph{BreastDCEDL-I-SPY2.}
The I-SPY2 cohort of BreastDCEDL
\cite{58_2026_SD} comprises pretreatment DCE-MRI acquisitions and
tumor masks from 982 patients enrolled in the multicenter I-SPY2 trial.
We use only its predefined 99-patient test split for zero-shot external
evaluation; no I-SPY2 images are used for model training, checkpoint
selection, or hyperparameter tuning. For each patient, the
metadata-designated pre-contrast acquisition serves as the source, while
the designated early and late post-contrast acquisitions serve as the
targets. Retaining the continuous axial span covered by the tumor mask
yields 7,612 paired slices, comprising 3,806 pairs for each target phase.

\paragraph{Preprocessing.}

Both cohorts assume a known lesion location for cropping. Images are paired across phases on the native acquisition grid without additional motion registration. For I-SPY2, the tumor mask defines a deterministic unilateral breast crop
shared across all phases and is not provided to the model. In both
datasets, all phases are normalized to the finite intensity range of the
pre-contrast acquisition, bicubically resized to \(256\times256\), and
replicated across three channels. For Duke, \(t\) is obtained from
patient-specific acquisition metadata. Because the released BreastDCEDL-I-SPY2 NIfTI files and metadata provide designated DCE phase indices but not patient-specific acquisition timestamps, we use the protocol-derived proxy \(\tilde{t}=(j_{\mathrm{target}}-j_{\mathrm{pre}})\times90\) seconds, where \(j_{\mathrm{pre}}\) and \(j_{\mathrm{target}}\) denote the metadata-designated pre-contrast and target phase indices, respectively. The 90-second interval is the midpoint of the 80--100-second temporal resolution specified by the I-SPY2 acquisition protocol.

\subsection{Implementation Details}
Inputs are resized to \(256\times256\) and replicated across three
channels. The frozen VQ-VAE uses a 4,096-entry codebook and ten residual
scales, \(\{1,2,3,4,5,6,8,10,13,16\}\), yielding a
\(32\times16\times16\) representation. K1--K4 form the fixed anchor,
while the aggregated re-quantized K5--K10 contribution, normalized with
training-set channel statistics, serves as the diffusion target.

The Denoiser is a 2D DiffusionModelUNet with channel widths
\([256,512,768]\) and two residual blocks per level, conditioned through
additive embeddings of the diffusion step and pre-to-target acquisition
interval. The Controller injects pre-contrast features through
zero-initialized convolutions. Using AdamW, we train the Denoiser for
60 epochs (\(5\times10^{-5}\), batch size 64), freeze it, and train the
Controller for 100 epochs (\(2.5\times10^{-5}\), batch size 32).
Training uses 1,000 diffusion steps, velocity prediction, BF16, and
gradient clipping at 1.0; inference uses 200-step DDIM sampling.
Experiments are conducted on one NVIDIA GeForce RTX 5090 GPU.

\subsection{Comparison with SOTAs}
\begin{figure*}[t]
    \centering
    \includegraphics[width=\textwidth]{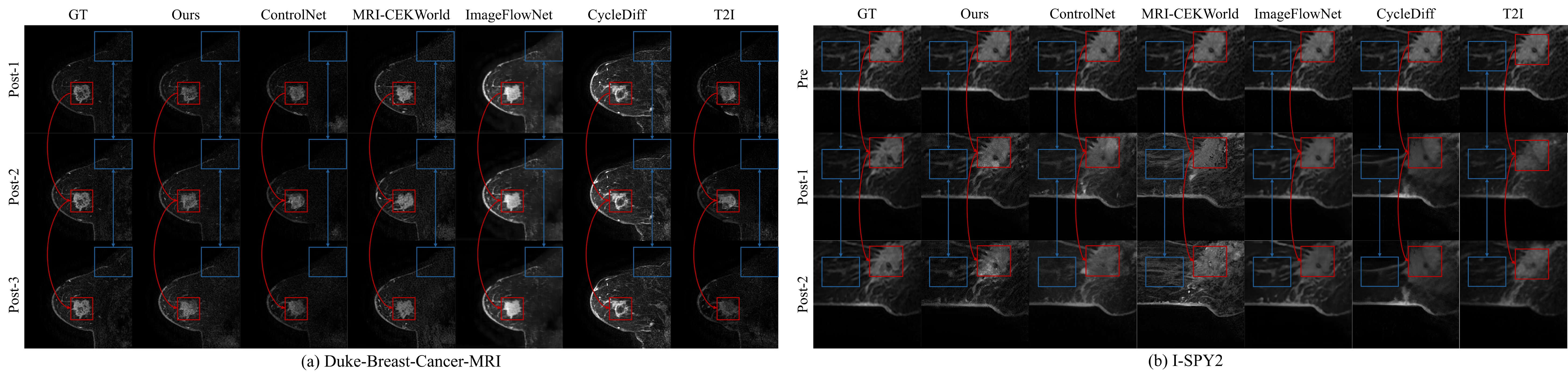}
    \caption{
Qualitative comparison on (a) the held-out Duke test set and (b) the zero-shot external I-SPY2 test set. Red and blue callouts mark
lesion enhancement and background anatomy, respectively.
}
    \label{fig:qualitative}
\end{figure*}
We compare with five representative baselines. ControlNet
\cite{55_2023_ICCV} and T2I-Adapter \cite{57_2024_AAAI} evaluate
full-target diffusion with trainable spatial-conditioning modules, while
CycleDiff \cite{28_2026_tip} represents cycle-consistent medical image
translation. For temporal modeling, ImageFlowNet
\cite{33_2025_ICASSP} learns multi-scale ODE/SDE dynamics, whereas MRI
CEKWorld \cite{35_2026_CVPR} constructs patient-specific latent templates
with temporal-trajectory regularization. These baselines cover controlled
full-target generation, cross-domain translation, and temporal dynamics,
allowing us to assess the benefit of fixing a reusable pre-contrast
anchor and generating only the compensatory suffix.

\subsubsection{Quantitative Comparison}

As shown in Table~\ref{tab:quantitative_comparison}, on the held-out
Duke test set, our method achieves the best MAE (0.034), RMSE (0.062),
SSIM (0.664), and LPIPS (0.170). Although ImageFlowNet obtains a
0.233-dB higher PSNR (24.713 vs.\ 24.480 dB), our method improves SSIM
from 0.614 to 0.664 and LPIPS from 0.188 to 0.170 relative to
ImageFlowNet. Without adaptation to I-SPY2, our method ranks first on
all five external-test metrics. Compared with the corresponding
runner-up, it reduces MAE by 0.006, RMSE by 0.003, and LPIPS by 0.136,
while increasing PSNR by 0.038 dB and SSIM by 0.071. The pronounced
SSIM and LPIPS gains support stronger structural and perceptual
fidelity under cross-dataset shift.

\subsubsection{Qualitative Evaluation}

As shown in Fig.~\ref{fig:qualitative}, our method preserves background
anatomy while closely following the reference phase-dependent lesion
enhancement in both cohorts. In the displayed zero-shot I-SPY2 example,
ControlNet blurs background structures, whereas MRI-CEKWorld,
CycleDiff, and T2I-Adapter introduce structural deformation or
hallucinated appearance. ImageFlowNet suppresses local details through
over-smoothing. CycleDiff additionally fails to reproduce the reference
early-to-late enhancement evolution. In contrast, our method maintains
spatial structure while adapting lesion enhancement, consistent with
the fixed-anchor design.

\subsection{Ablation Studies}

\subsubsection{Effect of Representation Allocation}
\begin{figure}[h]
    \centering
    \includegraphics[width=\linewidth]
    {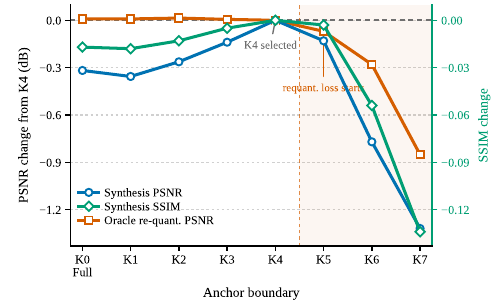}
    \caption{Effect of the anchor boundary \(K\) on the
    Duke-Breast-Cancer-MRI val set. All curves show changes relative to
    the selected \(K=4\), and \(K=0\) denotes full-latent prediction. The
    oracle re-quantization curve isolates the reconstruction loss induced
    by representation allocation.}
    \label{fig:representation-allocation}
\end{figure}
Figure~\ref{fig:representation-allocation} compares different anchor
boundaries relative to \(K=4\), which achieves 24.480 dB PSNR and 0.664
SSIM. Compared with full-latent prediction (\(K=0\)), it improves PSNR
by 0.318 dB and SSIM by 0.017. When the anchor extends to \(K=5\), the
oracle re-quantization gap increases from \(-0.009\) to \(-0.079\) dB
and grows thereafter. Since this loss persists even with target access,
it cannot be eliminated by improving suffix prediction alone. Thus,
\(K=4\) provides the best balance between source reuse and compensatory
capacity.

\subsubsection{Effects of Residual Re-Quantization, Temporal Conditioning,
and Text Conditioning}
\begin{table}[h]
    \centering

    \setlength{\tabcolsep}{3.5pt}
    \small
    \begin{tabular}{lcccc}
        \toprule
        \textbf{Variant} & \textbf{Re-quant.} & \textbf{Text}
        & \textbf{PSNR $\uparrow$} & \textbf{SSIM $\uparrow$} \\
        \midrule
        Full approach         & Yes & No  & \textbf{24.480} & \textbf{0.664} \\
        w/o Re-quantization   & No  & No  & 23.986 & 0.651 \\
        w/ Discrete phase labels   & Yes  & No  & 24.094 & 0.662\\
        w/ CLIP text          & Yes & Yes & 24.475 & \textbf{0.664} \\
        \bottomrule
    \end{tabular}
    \caption{Ablation of residual re-quantization, temporal conditioning,
and CLIP text conditioning at \(K=4\) on the
Duke-Breast-Cancer-MRI test set.}
    \label{tab:requant-text-ablation}
\end{table}
As shown in Table~\ref{tab:requant-text-ablation}, removing residual
re-quantization reduces PSNR by 0.494 dB and SSIM by 0.013, confirming
the importance of constructing the suffix under the fixed pre-contrast
anchor. Replacing the patient-specific elapsed acquisition time with a
discrete phase label decreases PSNR by 0.386 dB and SSIM by 0.002. This
degradation suggests that discrete phase categories discard
within-phase variation in the actual acquisition timing that is useful
for modeling contrast-enhancement dynamics.
In ultrasound, language supports questions about cardiac function \cite{xu2025echogpt} and can specify segmentation targets \cite{xu2026ultrasam3}. Adding CLIP text while
retaining continuous-time conditioning produces nearly identical
results (24.475 dB and 0.664), indicating that generic textual
descriptions provide little complementary information beyond the
pre-contrast image and elapsed-time conditions. We therefore retain
continuous-time conditioning and residual re-quantization while
omitting text conditioning from the final model.

\section{Discussion and Conclusion}
\label{sec:conclusion}

We presented a representation-allocation framework that fixes a stable
pre-contrast prefix and predicts only an anchor-compatible compensatory
suffix. Our method ranks first on four of five metrics on Duke and,
without adaptation, on all five metrics on external I-SPY2. Its improved
preservation of background anatomy and phase-dependent enhancement
supports target-dependent compensation over full-target generation. The allocation boundary depends on the tokenizer, data, and registration
quality.
Registration accuracy likewise matters when propagating anatomical labels for few-shot segmentation \cite{wang2026h2al}. Evaluation is currently limited to slice-wise synthesis and one
external cohort, with protocol-derived acquisition times for I-SPY2.
Future work will explore adaptive boundaries, volumetric modeling, and
additional external cohorts.

\section*{Acknowledgments}
This work was supported in part by the National Natural Science Foundation of China under Grants 62476055 and 62501285, by the Jiangsu Frontier Technology R\&D Program under Grant BF2026673, and by INSERM through the IAL and IRP calls. The authors thank the Big Data Computing Center of Southeast University for providing the computing facilities used for the numerical calculations in this paper.

{\small
\bibliography{refs}
}

\end{document}